\documentclass[10pt]{article}
\usepackage[preprint]{tmlr}

\usepackage{graphicx}
\usepackage{amsmath}
\usepackage{amssymb}
\usepackage{booktabs}

\usepackage[hidelinks]{hyperref}
\usepackage{url}
\usepackage[capitalize]{cleveref}

\title{Low-Data Visual Adaptation with Strong Full Fine-Tuning\\and Ensembling Baselines}

\author{\name Hadi Alsibassi \email halsibassi@argosresearch.com \\
      \addr Argos Research\\
      \AND
      \name Nawaf Ahmed \email nawaf@argosresearch.com \\
      \addr Argos Research\\
      \AND
      \name Hassan Ismail \email hismail@argosresearch.com \\
      \addr Argos Research\\[1.8em]
      \normalfont\textbf{Code:} \url{https://github.com/argosresearch/vtab1k-strong-baselines}}

\begin{document}

\maketitle

\begin{abstract}

Vision foundation models adapted using parameter-efficient fine-tuning (PEFT) have been reported to outperform conventional full fine-tuning (FFT) baselines on low-data benchmarks such as VTAB-1K. This has been attributed to overfitting caused by tuning all parameters of a model on limited data, a problem thought to be avoided by PEFT's restriction on trainable parameters acting as an implicit regularizer. We revise the VTAB-1K FFT baselines of four published pipelines. Without restricting trainable parameters, our revisions overturn the method rankings in two pipelines and reduce PEFT's advantage from as much as 8.6 points to at most 1.3 points in the other two. Using our revised FFT baselines, we revisit ensembling and report ensembles spanning a range of inference budgets. By ensembling a single revised FFT baseline with small task-specific networks trained from scratch, we achieve a state-of-the-art mean accuracy with at most 2.8{\%} additional inference FLOPs per task. We recommend that future VTAB-1K comparisons use these revised FFT baselines in place of the originals, and offer our ensemble results as a reference point for methods aiming to improve complementarity or reduce inference and training cost.

\end{abstract}

\begin{figure}[!t]
  \centering
  \includegraphics[width=\linewidth]{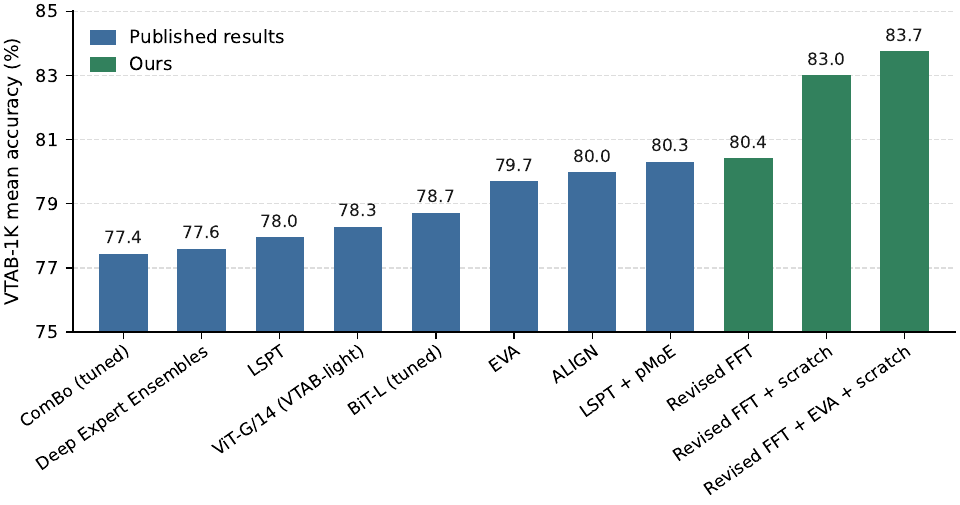}
  \caption{Our revised FFT baseline and ensembles compared with published VTAB-1K results (19-task mean accuracy): LSPT + pMoE~\citep{mo2025pmoe}, ALIGN~\citep{jia2021align}, EVA~\citep{paischer2025eva}, BiT-L~\citep{kolesnikov2020bit}, ViT-G/14~\citep{zhai2022scaling}, LSPT~\citep{mo2024lspt}, Deep Expert Ensembles~\citep{mustafa2020deep}, and ComBo~\citep{ramtoula2025combo}, whose 19-task mean we recompute from its per-task results.}
  \label{fig:fft-recovery}
\end{figure}

\section{Introduction}
\label{sec:intro}

The widespread availability of large-scale pre-trained foundation models has enabled multiple successful paradigms of adaptation to downstream tasks restricted by scarce or expensive data. Owing to general representations learned on a much larger distribution of data, these adaptations often outperform networks trained from scratch in computer vision~\citep{kornblith2019better}, natural-language processing~\citep{howard2018ulmfit}, and speech recognition~\citep{baevski2020wav2vec}. These large backbones are commonly adapted through either full fine-tuning (FFT), which updates all parameters of a model on the new data, or parameter-efficient fine-tuning (PEFT)~\citep{han2024peft, xin2026peft}, which updates only a small subset of existing or newly-added parameters. Compared to full fine-tuning, PEFT's restriction of trainable parameters allows for smaller memory requirements during training and less storage per adapted task. PEFT is also reported to outperform FFT baselines~\citep{jia2022vpt, mai2025lessons} on VTAB-1K~\citep{zhai2019vtab}, a low-data benchmark that evaluates an adaptation recipe across 19 visual tasks of varying datasets and class counts, permitting only 1,000 labeled images per task. 

Alongside these reported accuracy gaps are works that view FFT overfitting as a settled limitation in the low-data regime, necessitating extra data or trainable parameter restrictions. Proposed PEFT methods such as SSF~\citep{lian2022ssf} state that FFT ``inevitably causes the model to be over-fitted to the small target dataset,'' Consolidator~\citep{hao2023consolidator} claims FFT ``easily falls into an overfitting situation, leading to inferior performance,'' and SCT~\citep{zhao2024sct} that ``large models are prone to overfitting when tuning their massive weights on small downstream training data.'' On VTAB-1K, RLRR~\citep{dong2024rlrr} claims that FFT ``necessitates extensive data and meticulous experimental setups to prevent overfitting.'' Similar statements motivate Adapter+~\citep{steitz2024adapters} and others~\citep{he2023spt, zhang2025noah}. Among the investigations, \citet{mai2025lessons}, who describe VTAB-1K as a ``low-shot'' setting, highlight two groups of VTAB-1K tasks: those where FFT outperforms linear probing, and those where linear probing outperforms FFT, in which updating the pre-trained features ``may risk over-fitting.'' Since PEFT outperforms both approaches in both groups, they conclude that ``PEFT's superiority in both cases showcases its capacity to learn and its regularization role to prevent over-fitting.'' They further show that this gap narrows as more data is made available to both methods, a trend also observed for adapters~\citep{jia2022vpt}. This is contrasted with reports from few-shot classification, a data-scarce setting where FFT matches or outperforms PEFT once properly optimized~\citep{luo2023closer, luo2026fewtrans, mrabah2026fullft}. One such report, \citet{luo2026fewtrans}, explicitly contrasts their findings with VTAB-1K results, distinguishing their setting from the benchmark's by describing it instead as a ``many-shot'' benchmark, where accuracy gaps among methods emerge. In this work, we revise the FFT baselines of four published VTAB-1K pipelines and show that this narrows or reverses the reported gaps to PEFT, reconciling these VTAB-1K baselines with the few-shot literature. Having revised FFT baselines to be comparable with PEFT, we take the opportunity to use them as complementary ensemble partners with PEFT adaptations and networks trained from scratch.

Specifically, our contributions are twofold: (1) We show that revising the learning-rate search space and allowing separate learning rates for the classifier head and backbone narrow or reverse reported accuracy gaps between FFT and PEFT on VTAB-1K, using fewer training runs than each pipeline's PEFT method. We demonstrate this across three representative pipelines: the multi-PEFT study of \citet{mai2025lessons}; Adapter+~\citep{steitz2024adapters}, which already revises VPT's widely reused FFT baseline; and EVA~\citep{paischer2025eva}, a strong LoRA-based PEFT method. We further revise VPT~\citep{jia2022vpt} itself, where correcting the released code and applying the same changes leaves FFT ahead of VPT-Deep. (2) We provide ensemble baselines spanning multiple inference budgets. Ensembling our strongest revised FFT baseline with a small, task-specific network trained from scratch reaches 83.0{\%} mean accuracy on VTAB-1K, for at most 2.8{\%} additional inference FLOPs per task. Adding a PEFT adaptation of the same backbone further increases mean accuracy to 83.7{\%}. Together, these single-model and ensemble baselines offer concrete accuracy and inference-cost targets for future low-data visual adaptation methods. 
\section{Revisiting Full Fine-Tuning}
\label{sec:revisiting-fft}

\begin{figure}[t]
  \centering
  \includegraphics[width=\textwidth]{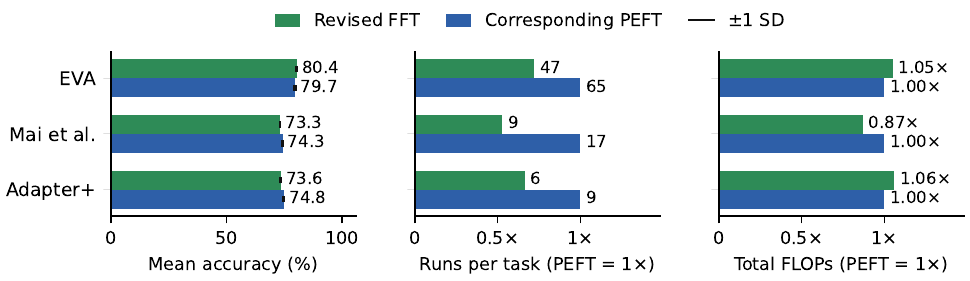}
  \caption{Accuracy and adaptation budget on VTAB-1K across 19 tasks
  (error bars: $\pm1$ SD across refit seeds), with training runs and
  protocol FLOPs shown relative to PEFT. For Mai et al., runs and
  FLOPs follow the single-refit protocol.}
  \label{fig:compute_accuracy}
\end{figure}

\subsection{Evaluation Protocol}

We evaluate FFT baselines and PEFT methods across three publicly released training pipelines, EVA~\citep{paischer2025eva}, \citet{mai2025lessons}, and Adapter+~\citep{steitz2024adapters}, on the VTAB-1K benchmark. EVA was chosen as a strong, representative LoRA-based PEFT method; Mai et al.'s LoRA due to their unifying study of PEFT methods in low-data vision; and Adapter+ because it already lowers the learning rate of its FFT baseline and reports improvements. We treat a fourth pipeline, VPT~\citep{jia2022vpt}, separately in \cref{tab:vpt}, since revising it also involves correcting its released code.

\paragraph{Pipeline and input data.} We score all three pipelines using the same preprocessed VTAB-1K release, replacing Adapter+'s original TFDS images and Mai et al.'s separate CIFAR-100 configuration. This can lower accuracy relative to the published pipelines, but does so uniformly across our reproduced and revised runs. We tested our revision using Mai et al.'s separate CIFAR-100 configuration and still see revised FFT improve CIFAR-100 by 23.9 points compared to 26.9 on the shared release. For vision foundation models, we use the same backbones used by the original pipelines for all methods. The EVA pipeline uses DINOv2-g/14~\citep{oquab2024dinov2}, while Mai et al.\ and Adapter+ use the original ViT-B/16 checkpoint pre-trained with supervision on ImageNet-21k~\citep{dosovitskiy2021vit}.

Within each pipeline, we reproduce the original FFT baseline and its corresponding PEFT method on these shared images with each pipeline's prescribed training protocol and backbone, with the seed extensions described below, as well as a revised FFT baseline that uses identical image data, backbone, optimizer, schedule, number of epochs, weight decay, augmentation, precision, batch size, and reporting, and differs only in the following: (1) a revised learning rate search space; (2) separate backbone and classifier learning rates.

For Adapter+, whose original FFT baseline uses a single configuration for all tasks, (1) amounts to selecting the backbone learning rate per task on the validation split, as its per-task PEFT variant does for the adapter rank.

\paragraph{Tuning and training budgets.} For each revised FFT baseline and its corresponding PEFT method, we compare the total number of tuning and refit runs per task under each pipeline's prescribed protocol (\cref{fig:compute_accuracy}), alongside total floating-point operations (FLOPs) across all 19 tasks. Training FLOPs are counted from the forward and backward passes per image, multiplied by the number of training images processed across tuning and refit runs. We also include validation and test forward passes, as well as method-specific initialization computations such as EVA's incremental SVD. Because the corresponding PEFT methods keep the pre-trained weight matrices frozen, they do not require calculating weight gradients for the vision backbone. This allows PEFT to use fewer FLOPs per run despite requiring more training runs (\cref{fig:compute_accuracy}).

\begin{table}[t]
  \centering
  \caption{FFT backbone learning rate grids ($\circ$ original, $\bullet$ revised, $\odot$ both; $^*$ rate with collapsed run(s) in \cref{tab:collapse}). EVA lists effective peak rates (twice the configured value). Each pipeline keeps its original layer-wise decay, where EVA uses $0.75$ while Mai et al.\ and Adapter+ use none.}
  \label{tab:grids}
  \medskip
  \footnotesize
  \setlength{\tabcolsep}{3.2pt}
  \begin{tabular}{@{}l*{10}{c}@{\hspace{4pt}}}
    \toprule
    Pipeline & \scriptsize 3e-6 & \scriptsize 1e-5 & \scriptsize 3e-5 & \scriptsize 1e-4 & \scriptsize 5e-4
    & \scriptsize 1e-3 & \scriptsize 1.5e-3 & \scriptsize 2e-3 & \scriptsize 5e-3 & \scriptsize 1e-2 \\
    \midrule
    EVA        & $\bullet$ & $\bullet$ & $\bullet$ & $\bullet$ & $\circ$ & $\odot$\rlap{$^*$} & $\circ$\rlap{$^*$} & $\circ$\rlap{$^*$} & $\circ$\rlap{$^*$} &                    \\
    Mai et al. & $\bullet$ & $\bullet$ & $\bullet$ & $\bullet$ &         & $\circ$            &                    &                    &                    & $\circ$\rlap{$^*$} \\
    Adapter+   &           & $\bullet$ & $\bullet$ & $\odot$   &         &                    &                    &                    &                    &                    \\
    \bottomrule
  \end{tabular}
\end{table}

\paragraph{Model selection, seeds, and reporting.} 

All methods select per-task hyper-parameters by splitting the available 1,000 labeled training images into a partition of 800 training and 200 validation examples, with the exception of the reproduced Adapter+ FFT baseline, which uses a single configuration across all tasks. For our revised FFT baseline in Adapter+, we utilize the hyper-parameter selection protocol of its per-task PEFT variant instead.

EVA selects the hyper-parameter configuration for each task (rank and learning rate for EVA; learning rate for FFT) using three searched tuning seeds, selecting the configuration with the highest mean accuracy on the held out validation set. The chosen configuration is then refitted on all 1,000 labeled images using five independent seed runs. We follow the same selection and refitting protocol for our reproduced FFT, revised FFT, and reproduced EVA. We report each task's mean test accuracy across the five refits and the equally weighted mean across all 19 tasks.

Mai et al.\ select the hyper-parameter configuration for each task (learning rate and weight decay $\in \{10^{-4}, 10^{-3}\}$ for FFT, plus rank for LoRA) using a single tuning seed, selecting the configuration with the highest validation accuracy at the final epoch. The chosen configuration is then refitted on all 1,000 labeled images using a single seed, and the test accuracy is reported at the best test epoch. We follow the same selection protocol for our reproduced FFT, revised FFT, and reproduced LoRA, but extend the refit to three seeds. Following Mai et al., we report the best-epoch test accuracy, and also check final-epoch accuracy in our analysis.

Adapter+ selects the adapter rank for each task on the held out validation set and refits the chosen configuration on all 1,000 labeled images using three independent seeds, reporting test accuracy at the final epoch. We select the backbone learning rate of our revised FFT on the validation set using a single tuning seed, and refit our revised FFT, reproduced FFT, and reproduced Adapter+ with three seeds. We report each task's mean test accuracy across the three refits.

While EVA reports the equally weighted mean across all 19 tasks, Mai et al.\ and Adapter+ report the mean of the three group averages. We use the 19-task mean for all three pipelines, which is lower than their averaging for the same per-task scores.

\subsection{Revised Fine-Tuning Baseline}

We detail our two modifications of the reproduced FFT baselines in all three pipelines to produce our revised FFT baselines.

\paragraph{Backbone learning rate.} We replace each pipeline's backbone learning rate search space with our own grid that lies almost entirely below the original (see \cref{tab:grids}). This is motivated by the large variation among seeds reported for some FFT baselines, such as EVA's FFT on KITTI ($68.8 \pm 23.6$) and Camelyon ($74.8 \pm 14.9$). Our reproductions identify training collapse as a contributor to this variability. Smaller learning rates are reported to make fine-tuning more stable~\citep{mosbach2021stability}.

\paragraph{Classifier-head learning rates.} All three original pipelines use the same base learning rate for both the backbone and the classifier head. Prior work uses larger learning rates for the task head than for the backbone~\citep{ren2023prepare} and reports better few-shot fine-tuning when the two are tuned separately~\citep{luo2023closer}. Because our revised grids lower the backbone learning rate, we separate the classifier head into its own parameter group while keeping its original initialization, weight decay, and schedule. In EVA, we also tune the head learning rate (either tied to the backbone or set to $3{\times}10^{-4}$ or $10^{-3}$), while in Mai et al.\ and Adapter+ we simply fix it to $10^{-3}$.

\subsection{Results and Analysis}

\begin{table}[t]
  \centering
  \caption{Per-task VTAB-1K test accuracy (\%), reporting mean $\pm$ sample std.\ dev.\ across five refit seeds in the EVA pipeline and three in Mai et al.\ and Adapter+. Tasks are grouped from top to bottom into Natural (7), Specialized (4), and Structured (8). Best result per pipeline is in bold; the final row reports the mean $\pm$ sample std.\ dev.\ across seeds of the equally weighted 19-task average.}
  \label{tab:main-fft-results}
  \medskip
  \begingroup
  \small
  \setlength{\tabcolsep}{2pt}
  \renewcommand{\arraystretch}{1.18}
  \begin{tabular*}{\textwidth}{@{\extracolsep{\fill}}lccc@{\hspace{12pt}}ccc@{\hspace{12pt}}ccc@{}}
    \toprule
    & \multicolumn{3}{c}{\shortstack{EVA pipeline\\DINOv2-g/14}}
    & \multicolumn{3}{c}{\shortstack{Mai et al.\ pipeline\\ViT-B/16 IN-21k}}
    & \multicolumn{3}{c}{\shortstack{Adapter+ pipeline\\ViT-B/16 IN-21k}} \\
    \cmidrule(lr){2-4}\cmidrule(lr){5-7}\cmidrule(lr){8-10}
    Task & \shortstack{FFT\\repro.} & \shortstack{FFT\\revised} & \shortstack{EVA\\repro.}
         & \shortstack{FFT\\repro.} & \shortstack{FFT\\revised} & \shortstack{LoRA\\repro.}
         & \shortstack{FFT\\repro.} & \shortstack{FFT\\revised} & \shortstack{Adapter+\\repro.} \\
    \midrule
    CIFAR-100 & $73.3_{\pm 1.6}$ & $83.4_{\pm 0.1}$ & $\mathbf{85.7}_{\pm 0.3}$ & $46.2_{\pm 1.2}$ & $\mathbf{73.1}_{\pm 0.2}$ & $72.2_{\pm 0.4}$ & $62.5_{\pm 1.1}$ & $\mathbf{76.2}_{\pm 0.3}$ & $75.4_{\pm 0.5}$ \\
    Caltech101 & $91.9_{\pm 0.8}$ & $94.8_{\pm 0.3}$ & $\mathbf{95.0}_{\pm 0.1}$ & $91.8_{\pm 1.0}$ & $93.6_{\pm 0.4}$ & $\mathbf{93.8}_{\pm 0.5}$ & $93.2_{\pm 0.2}$ & $\mathbf{93.6}_{\pm 0.2}$ & $93.3_{\pm 0.2}$ \\
    DTD & $77.7_{\pm 1.2}$ & $\mathbf{82.3}_{\pm 0.2}$ & $81.9_{\pm 0.5}$ & $61.6_{\pm 0.7}$ & $\mathbf{72.3}_{\pm 0.1}$ & $71.4_{\pm 0.4}$ & $70.0_{\pm 0.8}$ & $\mathbf{73.8}_{\pm 0.3}$ & $72.8_{\pm 0.6}$ \\
    Flowers102 & $98.9_{\pm 0.5}$ & $\mathbf{99.7}_{\pm 0.0}$ & $\mathbf{99.7}_{\pm 0.0}$ & $97.3_{\pm 0.5}$ & $\mathbf{99.3}_{\pm 0.1}$ & $99.1_{\pm 0.1}$ & $97.9_{\pm 0.1}$ & $\mathbf{99.1}_{\pm 0.1}$ & $\mathbf{99.1}_{\pm 0.0}$ \\
    Pets & $92.8_{\pm 0.4}$ & $95.0_{\pm 0.1}$ & $\mathbf{95.9}_{\pm 0.1}$ & $85.4_{\pm 0.5}$ & $\mathbf{91.6}_{\pm 0.1}$ & $91.2_{\pm 0.2}$ & $87.3_{\pm 0.4}$ & $\mathbf{91.9}_{\pm 0.2}$ & $91.5_{\pm 0.4}$ \\
    SVHN & $90.2_{\pm 0.8}$ & $87.7_{\pm 1.6}$ & $\mathbf{92.8}_{\pm 0.4}$ & $88.9_{\pm 0.6}$ & $\mathbf{90.5}_{\pm 0.3}$ & $88.4_{\pm 0.5}$ & $\mathbf{90.2}_{\pm 0.7}$ & $86.7_{\pm 0.5}$ & $88.9_{\pm 0.2}$ \\
    SUN397 & $55.9_{\pm 0.8}$ & $\mathbf{63.6}_{\pm 0.2}$ & $61.5_{\pm 0.2}$ & $35.9_{\pm 0.2}$ & $\mathbf{56.4}_{\pm 0.1}$ & $53.9_{\pm 0.4}$ & $39.4_{\pm 0.4}$ & $\mathbf{57.9}_{\pm 0.2}$ & $57.6_{\pm 0.0}$ \\
    \addlinespace[3pt]
    Camelyon & $79.8_{\pm 16.7}$ & $85.0_{\pm 0.3}$ & $\mathbf{87.9}_{\pm 0.8}$ & $86.0_{\pm 1.2}$ & $85.6_{\pm 0.2}$ & $\mathbf{87.3}_{\pm 0.0}$ & $86.7_{\pm 0.5}$ & $87.3_{\pm 1.0}$ & $\mathbf{87.4}_{\pm 0.3}$ \\
    EuroSAT & $94.0_{\pm 1.0}$ & $94.9_{\pm 0.2}$ & $\mathbf{96.8}_{\pm 0.3}$ & $91.2_{\pm 1.3}$ & $\mathbf{95.2}_{\pm 0.3}$ & $94.9_{\pm 0.2}$ & $95.5_{\pm 0.4}$ & $95.7_{\pm 0.2}$ & $\mathbf{96.0}_{\pm 0.3}$ \\
    RESISC45 & $90.2_{\pm 0.4}$ & $\mathbf{92.1}_{\pm 0.1}$ & $\mathbf{92.1}_{\pm 0.3}$ & $78.9_{\pm 2.1}$ & $\mathbf{86.4}_{\pm 0.6}$ & $85.6_{\pm 0.5}$ & $86.9_{\pm 0.7}$ & $86.9_{\pm 0.6}$ & $\mathbf{87.1}_{\pm 0.4}$ \\
    Retinopathy & $73.6_{\pm 0.0}$ & $\mathbf{76.6}_{\pm 0.4}$ & $76.1_{\pm 0.4}$ & $73.6_{\pm 0.0}$ & $\mathbf{75.8}_{\pm 0.2}$ & $73.6_{\pm 0.0}$ & $\mathbf{73.9}_{\pm 0.5}$ & $73.4_{\pm 0.9}$ & $72.5_{\pm 0.7}$ \\
    \addlinespace[3pt]
    CLEVR-Count & $94.1_{\pm 0.9}$ & $\mathbf{94.3}_{\pm 0.4}$ & $93.6_{\pm 4.4}$ & $50.2_{\pm 7.5}$ & $78.1_{\pm 0.2}$ & $\mathbf{83.6}_{\pm 0.3}$ & $65.0_{\pm 2.1}$ & $75.8_{\pm 1.9}$ & $\mathbf{83.7}_{\pm 0.4}$ \\
    CLEVR-Dist & $64.4_{\pm 0.7}$ & $64.6_{\pm 0.4}$ & $\mathbf{64.8}_{\pm 0.4}$ & $59.7_{\pm 2.4}$ & $63.2_{\pm 0.9}$ & $\mathbf{63.5}_{\pm 0.7}$ & $63.1_{\pm 0.7}$ & $\mathbf{63.5}_{\pm 3.1}$ & $61.4_{\pm 0.5}$ \\
    DMLab & $63.7_{\pm 1.4}$ & $\mathbf{64.1}_{\pm 1.1}$ & $61.5_{\pm 0.7}$ & $46.3_{\pm 1.1}$ & $\mathbf{51.5}_{\pm 1.1}$ & $50.9_{\pm 0.2}$ & $49.9_{\pm 0.5}$ & $50.6_{\pm 0.4}$ & $\mathbf{53.6}_{\pm 0.5}$ \\
    KITTI-Dist & $\mathbf{84.0}_{\pm 1.7}$ & $83.7_{\pm 1.6}$ & $\mathbf{84.0}_{\pm 1.0}$ & $77.3_{\pm 1.9}$ & $77.2_{\pm 0.6}$ & $\mathbf{81.5}_{\pm 1.4}$ & $80.1_{\pm 1.4}$ & $78.1_{\pm 0.4}$ & $\mathbf{80.5}_{\pm 2.4}$ \\
    dSprites-Loc & $75.7_{\pm 32.9}$ & $\mathbf{92.3}_{\pm 2.0}$ & $90.9_{\pm 0.8}$ & $73.3_{\pm 0.4}$ & $83.8_{\pm 0.9}$ & $\mathbf{86.4}_{\pm 0.7}$ & $83.4_{\pm 0.2}$ & $83.4_{\pm 0.8}$ & $\mathbf{88.0}_{\pm 0.2}$ \\
    dSprites-Ori & $\mathbf{64.7}_{\pm 0.6}$ & $64.1_{\pm 1.0}$ & $62.4_{\pm 0.7}$ & $46.8_{\pm 0.8}$ & $52.3_{\pm 0.2}$ & $\mathbf{53.2}_{\pm 0.1}$ & $51.9_{\pm 0.9}$ & $52.7_{\pm 0.9}$ & $\mathbf{54.5}_{\pm 1.0}$ \\
    sNORB-Azimuth & $46.3_{\pm 1.7}$ & $\mathbf{54.7}_{\pm 1.1}$ & $36.1_{\pm 0.7}$ & $30.7_{\pm 0.9}$ & $32.5_{\pm 0.6}$ & $\mathbf{36.7}_{\pm 0.6}$ & $32.5_{\pm 1.3}$ & $30.7_{\pm 0.4}$ & $\mathbf{35.1}_{\pm 1.1}$ \\
    sNORB-Elevation & $\mathbf{59.2}_{\pm 0.9}$ & $55.3_{\pm 0.4}$ & $55.0_{\pm 0.6}$ & $28.0_{\pm 0.9}$ & $34.7_{\pm 0.6}$ & $\mathbf{44.4}_{\pm 0.4}$ & $36.2_{\pm 0.7}$ & $40.7_{\pm 1.1}$ & $\mathbf{43.5}_{\pm 0.9}$ \\
    \midrule
    \textbf{19-task mean} & $77.4_{\pm 1.7}$ & $\mathbf{80.4}_{\pm 0.1}$ & $79.7_{\pm 0.2}$ & $65.7_{\pm 0.3}$ & $73.3_{\pm 0.0}$ & $\mathbf{74.3}_{\pm 0.1}$ & $70.8_{\pm 0.2}$ & $73.6_{\pm 0.2}$ & $\mathbf{74.8}_{\pm 0.2}$ \\
    \bottomrule
  \end{tabular*}
  \par\smallskip
  \parbox{\textwidth}{\scriptsize
  Scores follow each pipeline's choice of epoch, where Mai et al.\ use the best test epoch and the others use the final epoch, but are averaged over all 19 tasks rather than over the three task groups as in Mai et al.\ and Adapter+. Differences quoted in the text are computed from unrounded means.}
  \endgroup
\end{table}

\paragraph{Comparison with PEFT.}
In EVA, revised FFT gains 3.0 points over our reproduction to 80.4\%, beating reproduced EVA (79.7\%) and matching the best published result (80.3\%, \cref{fig:fft-recovery,tab:main-fft-results}). In Mai et al.\ and Adapter+, revised FFT gains 7.6 and 2.7 points, cutting PEFT's lead to 1.0 and 1.3 points. All three use fewer runs than PEFT, with 13\% fewer FLOPs in Mai et al.\ and 5--6\% more in EVA and Adapter+ (\cref{fig:compute_accuracy}).

\begin{table}[t]
  \centering
  \caption{FFT runs ending at chance accuracy at the final epoch (validation for tuning, test for refits).}
  \label{tab:collapse}
  \medskip
  \footnotesize
  \setlength{\tabcolsep}{5pt}
  \begin{tabular}{@{}lcccc@{}}
    \toprule
    & \multicolumn{2}{c}{Tuning runs} & \multicolumn{2}{c}{Refits} \\
    \cmidrule(lr){2-3}\cmidrule(l){4-5}
    Pipeline & Original & Revised & Original & Revised \\
    \midrule
    EVA        & 17/285 & 4/798 & 1/95 & 0/95 \\
    Mai et al. & 26/76  & 0/152 & 0/57 & 0/57 \\
    Adapter+   & --     & 0/57  & 0/57 & 0/57 \\
    \bottomrule
  \end{tabular}
  \par\smallskip
  {\scriptsize Chance accuracy is defined as $(a - 1/C)/(1 - 1/C) \le 0.05$ for accuracy $a$ over $C$ classes.}
\end{table}

\paragraph{Lower learning rates reduce training collapse.} We identify training collapse as a major source of original FFT's degraded performance and variability among seeds, quantified in \cref{tab:collapse} as runs that end within 5\% of uniform random guessing at the final epoch. This is a conservative estimate, as it does not catch runs that end above chance yet remain severely degraded. For example, at Mai et al.'s higher learning rate, SVHN ends at 23\% validation accuracy compared with 91\% at the lower rate. Having already lowered the FFT learning rate in its own revision of the baseline, Adapter+ never collapses, unlike EVA and Mai et al., whose original grids use higher rates where collapse occurs (marked with $^*$ in \cref{tab:grids}). In Mai et al., the higher of the two evaluated learning rates fails consistently during validation selection, causing the lower rate to be the only one picked for refits. In EVA, collapse is stochastic and varies across seeds of the same configuration, causing an unstable learning rate to slip past validation selection, collapsing original Camelyon and dSprites-Loc refits, driving the large seed variance on both tasks in \cref{tab:main-fft-results}. Under our revised grids, collapse disappears in Mai et al.\ and Adapter+, and no refits collapse in EVA (shrinking its 19-task mean standard deviation from $1.7$ to $0.1$), leaving only four collapsed tuning runs at the top of EVA's revised grid.

\paragraph{Both changes improve non-collapsing runs.} Beyond simply remedying collapse, our modifications improve healthy runs. In Adapter+, which never collapses, giving the classifier head its own learning rate while keeping the original backbone rate raises 19-task mean accuracy from $70.8\%$ to $72.2\%$. Adding a lower backbone search space on top brings it to $73.6\%$. In EVA, both modifications and their combination are chosen by validation (\cref{tab:selected-configs}), with tasks selecting lower tied learning rates as well as separate head rates.

\paragraph{Revised FFT remains stable at the final epoch.} Because Mai et al.\ report the best test epoch, we follow the same protocol in \cref{tab:main-fft-results} for comparability. When scored at the final epoch instead, original FFT drops by $7.3$ points, whereas LoRA drops by less than a point. Our revised FFT not only improves over the original FFT baseline under their protocol, it also drops by less than a point at the final epoch, removing original FFT's reliance on test-set checkpoint selection.

\begin{table}[t]
  \centering
  \caption{VTAB-1K test accuracy (\%) in the VPT pipeline, reporting mean $\pm$ sample std.\ dev.\ across five refit seeds.}
  \label{tab:vpt}
  \medskip
  \footnotesize
  \setlength{\tabcolsep}{5pt}
  \begin{tabular}{@{}lcccccc@{}}
    \toprule
    Method & Natural & Specialized & Structured & 19-task mean & Runs & Rel.\ FLOPs \\
    \midrule
    FFT, original & $73.4_{\pm 0.3}$ & $82.3_{\pm 0.3}$ & $48.5_{\pm 0.8}$ & $64.8_{\pm 0.2}$ & 8+5 & $0.33\times$ \\
    FFT, corrected & $77.1_{\pm 0.3}$ & $\mathbf{85.4}_{\pm 0.7}$ & $60.4_{\pm 0.5}$ & $71.8_{\pm 0.1}$ & 4+5 & $0.24\times$ \\
    \quad + head rate $10^{-3}$ & $\mathbf{82.1}_{\pm 0.2}$ & $85.2_{\pm 0.6}$ & $58.4_{\pm 0.5}$ & $72.8_{\pm 0.1}$ & 4+5 & $0.24\times$ \\
    \quad + our backbone rates & $75.6_{\pm 0.3}$ & $84.6_{\pm 0.4}$ & $\mathbf{61.0}_{\pm 0.7}$ & $71.4_{\pm 0.3}$ & 4+5 & $0.24\times$ \\
    \quad + both & $81.7_{\pm 0.1}$ & $84.3_{\pm 0.5}$ & $59.2_{\pm 0.4}$ & $72.8_{\pm 0.1}$ & 4+5 & $0.24\times$ \\
    \addlinespace[2pt]
    FFT, revised (all 16 configurations) & $82.0_{\pm 0.1}$ & $85.0_{\pm 0.3}$ & $60.9_{\pm 0.5}$ & $\mathbf{73.7}_{\pm 0.1}$ & 16+5 & $0.51\times$ \\
    \addlinespace[2pt]
    VPT-Deep, corrected & $80.0_{\pm 0.5}$ & $83.8_{\pm 0.6}$ & $55.6_{\pm 4.0}$ & $70.5_{\pm 1.6}$ & 40+5 & $1.00\times$ \\
    \bottomrule
  \end{tabular}
  \par\smallskip
  \parbox{\textwidth}{\scriptsize Runs show tuning plus refits per task and FLOPs are relative to VPT-Deep at its published prompt lengths. Published 19-task means are $65.6$ for FFT and $69.4$ for VPT-Deep~\citep{jia2022vpt}.}
\end{table}

\paragraph{Visual Prompt Tuning (VPT) baseline.} For VPT~\citep{jia2022vpt}, we first fix two issues in the released code before applying the same learning-rate changes: we switch input normalization from ImageNet statistics to $0.5 / 0.5$ (as in \citet{steitz2024adapters}) and replace the $\sqrt{2/C}$ classifier-head initialization with a truncated normal of standard deviation $0.02$. Both corrected FFT and VPT-Deep results are reported in \cref{tab:vpt}, with per-task scores in \cref{app:vpt}.

\section{Ensemble Baselines}

Ensembling is a method used to combine the predictions of multiple independently trained models in an attempt to boost accuracy at the cost of increased training and inference budget~\citep{lakshminarayanan2017ensembles}. This is most useful when adaptations make different mistakes~\citep{gontijo2022no}, allowing them to compensate for each other instead. Given that ensembles have produced state-of-the-art results in low-data visual adaptation~\citep{mustafa2020deep}, we revisit them with our revised FFT models and report the accuracy they reach across a range of inference budgets. We hope these results are a useful point of comparison for future work on complementarity.

\subsection{Ensemble Construction}

For each of VTAB-1K's 19 tasks, an ensemble combines $M$ members that are trained or adapted independently. The ensemble's class prediction $\hat{y}$ for input $x$ is computed as
\begin{equation}
\hat{y}(x) = \arg\max_c \sum_{m=1}^{M} w_m \log p_m(c \mid x; \tau_m),
\end{equation}
where $p_m(\cdot \mid x; \tau_m) = \mathrm{softmax}(z_m(x)/\tau_m)$ are member $m$'s temperature-scaled probabilities from its logits $z_m(x)$ with temperature $\tau_m > 0$~\citep{guo2017calibration}, and $w_m \ge 0$ ($\sum_{m=1}^{M} w_m = 1$) is its weight in the ensemble. Similar to our hyperparameter search for single-model adaptations on VTAB-1K, we train each member independently per task on 800 images, and use the remaining 200 to first select each member's temperature $\tau_m$ over the log-spaced grid $\tau_m^{-1} \in \{2^{k/4}\}_{k=-16}^{8}$ to minimize its individual validation log-loss, and then, with $\tau_m$ fixed, jointly assign weights $w_1, \dots, w_M$ on a $0.1$-step simplex to minimize the validation log-loss of $\mathrm{softmax}\!\left(\sum_{m=1}^{M} w_m \log p_m(\cdot \mid x; \tau_m)\right)$. Both $\tau_m$ and $w_m$ are then applied unchanged to an ensemble composed of the same members retrained on all 1,000 images, and evaluated on the test set.

\paragraph{Model members and combinations.} To maintain comparability with our single-model results, we construct our ensembles from the exact models already adapted in the EVA pipeline and reported in \cref{tab:main-fft-results}: revised FFT (F), original FFT (O), and reproduced EVA (P). We also train task-specific members using randomly initialized ResNet-50 v2~\citep{he2016identity} models, which we refer to as scratch networks (S). We evaluate all combinations of revised FFT, PEFT, and scratch (F + S, P + S, F + P, and F + P + S), as well as the corresponding ensembles with original FFT in place of revised FFT (O + S, O + P, and O + P + S). Each combination is evaluated using three seeds (the first three refit seeds of F, O, and P paired with three scratch seeds per task); single-model rows in \cref{tab:ensembles} use this same three-seed subset. The temperatures and weights are fitted once per task, on validation predictions from a single training-split model per member (seed 0), and are shared across the three seeds. As same-model baselines, we also ensemble all three refit seeds of each individual model ($3\times\text{S}$, $3\times\text{O}$, $3\times\text{P}$, and $3\times\text{F}$) using equal weights ($w_m = 1/3$) under the same temperature-scaled log-probability rule.

\paragraph{Training scratch networks.} Keeping in line with VTAB rules and our single-model pipelines, we run the same protocol on each of the 19 tasks, using the same split of 800 training images and 200 validation images for hyperparameter selection.

We perform a per-task two-step search, scoring each run across four validation views (direct resize or center crop, at 224 or 320 pixels) since the best test-time input depends on the training augmentation. We first train six augmentation settings for 2,500 steps on the 800 training images and keep the setting with the highest validation accuracy. We then train the chosen augmentation for 5,000 steps at two learning rates, keeping the learning rate and view with the highest validation accuracy. The chosen configuration is then used to train three seeds on all 1,000 images.

This results in a total of 8 search runs and 3 final runs per task. Using the same accounting of training and tuning budget for our single-model methods, we count 12{\%} of the training FLOPs used by revised FFT in the EVA pipeline. All scratch models are trained with Adam (weight decay $10^{-4}$, batch size 256, step learning-rate decay) at $224\times 224$ without horizontal flips; selected per-task configurations are given in \cref{tab:selected-configs} (\cref{app:configs}).

\subsection{Results}

\begin{table}[t]
  \centering
  \caption{VTAB-1K test accuracy (\%) and mean relative inference FLOPs across 19 tasks in the EVA pipeline, reporting mean $\pm$ sample std.\ dev.\ across three seeds.}
  \label{tab:ensembles}
  \medskip
  \footnotesize
  \setlength{\tabcolsep}{6pt}
  \begin{tabular}{@{}lccccc@{}}
    \toprule
    Model / Ensemble & Natural & Specialized & Structured & 19-task mean & Rel.\ FLOPs \\
    \midrule
    S (scratch ResNet-50 v2) & 45.5 & 73.9 & 58.3 & $56.9_{\pm 0.3}$ & $0.02\times$ \\
    O (original FFT)         & 82.8 & 86.4 & 67.6 & $77.2_{\pm 2.0}$ & $1.00\times$ \\
    P (EVA)                  & 87.5 & 88.2 & 68.8 & $79.8_{\pm 0.2}$ & $1.01\times$ \\
    F (revised FFT)          & 86.6 & 87.2 & 71.5 & $80.3_{\pm 0.1}$ & $1.00\times$ \\
    \midrule
    O + S                    & 83.3 & 84.4 & 75.8 & $80.4_{\pm 0.2}$ & $1.02\times$ \\
    P + S                    & 87.6 & 88.6 & 75.0 & $82.5_{\pm 0.1}$ & $1.03\times$ \\
    F + S                    & 87.3 & 87.9 & 76.9 & $83.0_{\pm 0.1}$ & $1.02\times$ \\
    \midrule
    O + P                    & 87.6 & 88.7 & 71.8 & $81.2_{\pm 0.2}$ & $2.01\times$ \\
    F + P                    & 87.9 & 88.7 & 72.6 & $81.6_{\pm 0.1}$ & $2.01\times$ \\
    \midrule
    O + P + S                & 87.7 & 88.7 & 76.5 & $83.2_{\pm 0.2}$ & $2.03\times$ \\
    F + P + S                & \textbf{88.0} & 88.8 & \textbf{77.5} & $\mathbf{83.7}_{\pm 0.0}$ & $2.03\times$ \\
    \midrule
    $3\times$ S (scratch ResNet-50 v2) & 47.5 & 75.3 & 60.1 & $58.6$ & $0.07\times$ \\
    $3\times$ O (original FFT)         & 85.8 & 87.8 & 72.8 & $80.8$ & $3.00\times$ \\
    $3\times$ P (EVA)                  & 87.9 & \textbf{88.9} & 69.8 & $80.5$ & $3.02\times$ \\
    $3\times$ F (revised FFT)          & 87.2 & 87.4 & 73.2 & $81.4$ & $3.00\times$ \\
    \bottomrule
  \end{tabular}
  \par\smallskip
  \parbox{\textwidth}{\scriptsize
  Rel.\ FLOPs are normalized to one DINOv2-g/14 FFT forward pass ($299.4$ GFLOPs) and averaged across tasks: scratch ResNet-50 v2 adds $1.4\%$ at $224\text{px}$ (8 tasks) and $2.8\%$ at $320\text{px}$ (11 tasks), and EVA counts unmerged LoRA adapters. The $3\times$ baselines combine all three refit seeds into a single ensemble with equal weights ($w_m = 1/3$, so no std.\ dev.\ is reported). Best score per column is in bold.}
\end{table}

In \cref{tab:ensembles}, we report the 19-task mean accuracy and relative inference FLOPs of our single models and ensembles. Although the scratch networks perform poorly on their own ($56.9\%$), ensembling one with either revised FFT or EVA increases the 19-task mean by $2.7$ points, reaching $83.0\%$ with revised FFT for at most $2.8\%$ additional inference FLOPs. Most of these gains come from the Structured tasks (\cref{app:ensembles}). Ensembling revised FFT with EVA instead adds $1.3$ points over revised FFT while requiring roughly double the inference FLOPs, though the improvements are spread across all three task groups.

Ensembling any pair of different model types beats the individual models, and using all three together reaches $83.7\%$. Simple three-seed ensembles of a single adapted backbone only reach $81.4\%$ in \cref{tab:ensembles}, even at three times the inference FLOPs. Across all ensembles we test, replacing revised FFT with the original FFT baseline lowers accuracy.

\section{Related Work}
\label{sec:related}

\paragraph{Full fine-tuning optimization under limited supervision.} \citet{dhillon2020baseline} show that FFT is a strong baseline in few-shot classification, and \citet{luo2023closer} find that FFT outperforms partial fine-tuning methods when compared on the same backbone and given a smaller learning rate for the backbone than for the classifier head. In few-shot CLIP adaptation, where updating the image encoder was thought worse than prompt tuning~\citep{zhou2022coop}, \citet{liu2025swat} show that fully fine-tuning the image encoder using only the few-shot images, with a smaller learning rate than the classifier, surpasses prior methods. \citet{mrabah2026fullft} trace Adam's collapse in few-shot CLIP adaptation to oversized adaptive updates, showing that plain SGD outperforms representative PEFT methods and that rescaling Adam's updates recovers SGD-level accuracy. Studies of fine-tuning stability in language models show that smaller learning rates improve stability~\citep{mosbach2021stability}, and \citet{ren2023prepare} show that how the task head is prepared before fine-tuning affects downstream accuracy. These works highlight the risk of disregarding FFT in low-data regimes without principled optimization, but have not affected the baselines or prevailing views in VTAB-1K reports.
\paragraph{PEFT's reported advantage in limited supervision.} Prior works that evaluate VTAB-1K report FFT underperforming their best PEFT methods on the benchmark~\citep{jia2022vpt,steitz2024adapters,mai2025lessons,paischer2025eva}, and certain works treat FFT overfitting as a settled limitation in low-data regimes~\citep{lian2022ssf,hao2023consolidator,zhao2024sct,dong2024rlrr,he2023spt,zhang2025noah}. One study in the few-shot setting distinguishes VTAB-1K as a ``many-shot'' regime~\citep{luo2026fewtrans}. \citet{steitz2024adapters} update the VPT FFT baseline by fixing input normalization and changing the training recipe, though Adapter+ still scores higher. \citet{mai2025lessons} observe that tuned PEFT methods perform similarly to one another while still beating FFT. Across four released pipelines~\citep{jia2022vpt,steitz2024adapters,mai2025lessons,paischer2025eva}, we show that revising FFT's learning rates narrows or reverses these gaps, improving further upon Adapter+'s revised FFT baseline. In VPT's own pipeline, we additionally correct the input normalization identified by \citet{steitz2024adapters} and the classifier-head initialization.

\paragraph{Ensembles and multi-model transfer learning.} Prior work shows that models fine-tuned from the same pre-trained checkpoint tend to stay in the same loss basin~\citep{neyshabur2020transferred,sadrtdinov2023stay}, allowing methods like model soups~\citep{wortsman2022soups} and WiSE-FT~\citep{wortsman2022wiseft} to average weights directly at no extra inference cost. \citet{gontijo2022no} find that models with divergent training setups make less correlated errors, showing that models with weak standalone performance can improve stronger models. Side-Tuning~\citep{zhang2020sidetuning} and LEVI~\citep{roh2024levi} jointly train a side network alongside a frozen pre-trained backbone, merging features at the output or across intermediate layers. In a recommendation ablation, LEVI also finds that averaging a fine-tuned model with a small scratch network beats ensembling two fine-tuned models, but does not test this in vision.

\paragraph{Multi-model adaptation on VTAB-1K.} \citet{mai2025lessons} find that different PEFT adaptations of a single backbone make different mistakes, opening the door for ensembling. Multi-backbone methods such as pMoE~\citep{mo2025pmoe} and ComBo~\citep{ramtoula2025combo} combine prompted representations or features across multiple foundation models. For low-data ensembling on VTAB-1K, \citet{mustafa2020deep} evaluate several ensembles, including those composed only of models trained from scratch, conclude that ``training from scratch is hopeless'' in this regime, and instead select ensembles from a pool of pre-trained backbones. We train small task-specific networks from scratch, but pair them with adapted pre-trained models instead. We combine predictions only after independently optimized training runs, improving much larger adaptations at minimal extra inference cost.

\section{Conclusions and Future Work}
\label{sec:conclusions}

Across four released VTAB-1K pipelines, revising FFT learning-rate optimization, and in VPT also correcting the released code, narrows or reverses PEFT's reported accuracy advantage with fewer training runs than PEFT, reconciling VTAB-1K with the few-shot literature. Using our strongest revised FFT baseline, pairing it with a small task-specific network trained independently from scratch reaches $83.0\%$ mean accuracy for at most $2.8\%$ extra inference FLOPs, and adding EVA reaches $83.7\%$. Both ensembles sit above prior single-model and multi-model results we found in the literature (\cref{fig:fft-recovery}), showing that stronger FFT baselines and independent scratch partners offer strong accuracy-versus-inference-cost reference points.

\paragraph{Limitations.} Although revised FFT uses fewer training runs than PEFT across all four pipelines, our comparisons are not budget matched in every pipeline, using slightly higher total FLOPs than PEFT in EVA and Adapter+. Our revised FFT does not address PEFT's lower training memory or per-task storage requirements. Our evaluation is restricted to VTAB-1K, two pre-trained backbones (DINOv2-g/14 and ViT-B/16), and four pipelines, with ensembles evaluated only in the EVA pipeline, where lowering the learning-rate grid heavily reduces rather than completely eliminates tuning collapse in EVA. Finally, we do not address how to predict ahead of time when training a scratch network is worth the extra cost. On tasks where the adapted foundation model is already strong, particularly Natural and Specialized tasks, a scratch network adds little and fitting ensemble weights on 200 validation images can occasionally lower accuracy on an individual task.

\paragraph{Recommendations and future work.} We recommend future comparisons in the limited-supervision regime scrutinize seemingly weak FFT baselines. On VTAB-1K, we suggest using revised baselines in place of legacy configurations. As a general recipe, this means using matched backbones, matched compute budgets, correct input normalizations, lower backbone learning rates, and decoupled backbone and head learning rates. For future multi-model methods, we also recommend seed-ensembling and scratch-ensembling respectively as simple and inference-efficient baselines to compare against. Understanding how to induce complementarity and predicting where pre-trained representations might require a scratch partner without pre-training bias before having to train the networks remain open directions for future work.

\subsubsection*{Acknowledgments}
The authors used AI tools to assist with code generation, formatting, and editing. Research ideas and direction were solely the authors'. All code generated, reported results, and writing in this paper have been manually reviewed by the authors, who take full responsibility for the content.

\clearpage
\bibliography{main}
\bibliographystyle{tmlr}

\clearpage
\appendix
\section{Selected Per-Task Hyperparameters}
\label{app:configs}

\begin{table}[h!]
  \centering
  \caption{Selected per-task hyperparameters.}
  \label{tab:selected-configs}
  \medskip
  \footnotesize
  \setlength{\tabcolsep}{4.5pt}
  \begin{tabular}{@{}l cc cc c cccc@{}}
    \toprule
    & \multicolumn{2}{c}{EVA (DINOv2-g/14)}
    & \multicolumn{2}{c}{Mai et al.\ (ViT-B/16)}
    & \multicolumn{1}{c}{\shortstack{Adapter+\\(ViT-B/16)}}
    & \multicolumn{4}{c}{Scratch ResNet-50 v2} \\
    \cmidrule(lr){2-3}\cmidrule(lr){4-5}\cmidrule(lr){6-6}\cmidrule(l){7-10}
    Task & LR & Head LR & LR & WD & LR & Crop & Dist. & LR & View \\
    \midrule
    CIFAR-100        & $3{\times}10^{-5}$ & $3{\times}10^{-4}$ & $3{\times}10^{-6}$ & $10^{-3}$ & $1{\times}10^{-5}$ & mild & on  & $2{\times}10^{-4}$ & cc224  \\
    Caltech101       & $1{\times}10^{-4}$ & $3{\times}10^{-4}$ & $3{\times}10^{-5}$ & $10^{-4}$ & $1{\times}10^{-4}$ & inc. & on  & $2{\times}10^{-4}$ & cc320  \\
    DTD              & $1{\times}10^{-4}$ & $3{\times}10^{-4}$ & $3{\times}10^{-5}$ & $10^{-4}$ & $3{\times}10^{-5}$ & inc. & on  & $2{\times}10^{-4}$ & cc320  \\
    Flowers102       & $3{\times}10^{-5}$ & $3{\times}10^{-4}$ & $1{\times}10^{-4}$ & $10^{-3}$ & $1{\times}10^{-4}$ & inc. & on  & $2{\times}10^{-4}$ & cc320  \\
    Pets             & $1{\times}10^{-5}$ & $1{\times}10^{-5}$ & $3{\times}10^{-6}$ & $10^{-4}$ & $1{\times}10^{-5}$ & inc. & on  & $2{\times}10^{-4}$ & cc320  \\
    SVHN             & $1{\times}10^{-3}$ & $3{\times}10^{-4}$ & $1{\times}10^{-4}$ & $10^{-3}$ & $3{\times}10^{-5}$ & mild & on  & $2{\times}10^{-4}$ & cc224  \\
    SUN397           & $1{\times}10^{-4}$ & $1{\times}10^{-4}$ & $3{\times}10^{-6}$ & $10^{-3}$ & $1{\times}10^{-5}$ & inc. & on  & $2{\times}10^{-4}$ & res224 \\
    \addlinespace[3pt]
    Camelyon         & $3{\times}10^{-6}$ & $3{\times}10^{-6}$ & $3{\times}10^{-6}$ & $10^{-3}$ & $1{\times}10^{-4}$ & mild & off & $2{\times}10^{-4}$ & res320 \\
    EuroSAT          & $3{\times}10^{-5}$ & $3{\times}10^{-4}$ & $1{\times}10^{-4}$ & $10^{-3}$ & $3{\times}10^{-5}$ & inc. & on  & $2{\times}10^{-4}$ & cc320  \\
    RESISC45         & $3{\times}10^{-5}$ & $3{\times}10^{-5}$ & $1{\times}10^{-4}$ & $10^{-3}$ & $3{\times}10^{-5}$ & inc. & on  & $2{\times}10^{-4}$ & res320 \\
    Retinopathy      & $3{\times}10^{-5}$ & $1{\times}10^{-3}$ & $1{\times}10^{-4}$ & $10^{-4}$ & $3{\times}10^{-5}$ & inc. & off & $2{\times}10^{-4}$ & res320 \\
    \addlinespace[3pt]
    CLEVR-Count      & $3{\times}10^{-5}$ & $3{\times}10^{-5}$ & $3{\times}10^{-6}$ & $10^{-3}$ & $1{\times}10^{-5}$ & mild & on  & $2{\times}10^{-5}$ & res224 \\
    CLEVR-Dist       & $1{\times}10^{-4}$ & $1{\times}10^{-4}$ & $3{\times}10^{-6}$ & $10^{-4}$ & $1{\times}10^{-5}$ & res. & on  & $2{\times}10^{-5}$ & res224 \\
    DMLab            & $1{\times}10^{-3}$ & $3{\times}10^{-4}$ & $1{\times}10^{-4}$ & $10^{-4}$ & $1{\times}10^{-4}$ & inc. & on  & $2{\times}10^{-4}$ & res320 \\
    KITTI-Dist       & $1{\times}10^{-3}$ & $1{\times}10^{-3}$ & $3{\times}10^{-6}$ & $10^{-3}$ & $1{\times}10^{-5}$ & mild & off & $2{\times}10^{-5}$ & res224 \\
    dSprites-Loc     & $1{\times}10^{-3}$ & $1{\times}10^{-3}$ & $1{\times}10^{-4}$ & $10^{-3}$ & $1{\times}10^{-4}$ & res. & on  & $2{\times}10^{-4}$ & res224 \\
    dSprites-Ori     & $1{\times}10^{-3}$ & $1{\times}10^{-3}$ & $1{\times}10^{-4}$ & $10^{-3}$ & $1{\times}10^{-4}$ & inc. & on  & $2{\times}10^{-4}$ & cc320  \\
    sNORB-Azimuth    & $1{\times}10^{-3}$ & $3{\times}10^{-4}$ & $1{\times}10^{-4}$ & $10^{-4}$ & $3{\times}10^{-5}$ & mild & on  & $2{\times}10^{-4}$ & res224 \\
    sNORB-Elevation  & $1{\times}10^{-3}$ & $1{\times}10^{-3}$ & $1{\times}10^{-4}$ & $10^{-3}$ & $1{\times}10^{-5}$ & inc. & off & $2{\times}10^{-5}$ & res320 \\
    \bottomrule
  \end{tabular}
\end{table}

\clearpage
\section{Per-Task Ensemble Results}
\label{app:ensembles}

\begin{table}[h!]
  \centering
  \caption{Per-task VTAB-1K test accuracy (\%) for all single models and cross-model ensembles in \cref{tab:ensembles}, averaged across three seeds in the EVA pipeline. Tasks are grouped from top to bottom into Natural (7), Specialized (4), and Structured (8). Best score per task (row) is in bold.}
  \label{tab:ensembles-per-task}
  \medskip
  \scriptsize
  \setlength{\tabcolsep}{3.5pt}
  \renewcommand{\arraystretch}{1.15}
  \begin{tabular*}{\textwidth}{@{\extracolsep{\fill}}l*{11}{c}@{}}
    \toprule
    Task & S & O & P & F & O+S & P+S & F+S & O+P & F+P & O+P+S & F+P+S \\
    \midrule
    CIFAR-100        & 17.1 & 72.5 & 85.7 & 83.4 & 72.5 & 85.7 & 83.4 & 85.7 & \textbf{85.9} & 85.7 & \textbf{85.9} \\
    Caltech101       & 57.5 & 92.4 & 95.0 & 94.6 & 92.5 & 95.1 & 94.7 & 94.7 & 95.1 & 94.9 & \textbf{95.2} \\
    DTD              & 39.5 & 77.1 & 82.0 & \textbf{82.3} & 77.3 & 82.0 & \textbf{82.3} & 82.2 & \textbf{82.3} & 82.2 & \textbf{82.3} \\
    Flowers102       & 66.3 & 98.8 & \textbf{99.7} & \textbf{99.7} & 98.9 & \textbf{99.7} & \textbf{99.7} & \textbf{99.7} & \textbf{99.7} & \textbf{99.7} & \textbf{99.7} \\
    Pets             & 40.9 & 92.7 & \textbf{95.9} & 95.0 & 92.7 & \textbf{95.9} & 95.0 & \textbf{95.9} & 95.3 & \textbf{95.9} & 95.3 \\
    SVHN             & 87.6 & 90.3 & 92.6 & 87.1 & 93.0 & 93.5 & 92.0 & 93.5 & 93.1 & \textbf{93.8} & 93.7 \\
    SUN397           & 9.4 & 55.8 & 61.4 & 63.7 & 55.9 & 61.4 & 63.7 & 61.6 & \textbf{63.8} & 61.6 & \textbf{63.8} \\
    \addlinespace[3pt]
    Camelyon         & 77.7 & 87.2 & 87.6 & 85.1 & 77.7 & 88.0 & 85.6 & \textbf{88.1} & 87.9 & 88.0 & \textbf{88.1} \\
    EuroSAT          & 84.9 & 94.4 & 96.8 & 95.0 & 95.0 & \textbf{97.0} & 95.6 & 96.8 & 96.7 & 96.9 & 96.8 \\
    RESISC45         & 59.4 & 90.5 & 92.1 & 92.1 & 90.9 & 92.6 & 92.5 & 93.1 & 92.5 & \textbf{93.2} & 92.6 \\
    Retinopathy      & 73.7 & 73.6 & 76.2 & 76.4 & 74.1 & 76.7 & 77.8 & 76.6 & \textbf{77.9} & 76.6 & \textbf{77.9} \\
    \addlinespace[3pt]
    CLEVR-Count      & 53.7 & 94.5 & 95.7 & 94.3 & 94.5 & 95.7 & 94.4 & 96.9 & \textbf{97.0} & 96.9 & \textbf{97.0} \\
    CLEVR-Dist       & 58.8 & 64.1 & 64.8 & 64.5 & 64.2 & 66.1 & 65.1 & 66.2 & 66.0 & 66.3 & \textbf{66.4} \\
    DMLab            & 40.2 & 64.1 & 61.5 & 64.2 & 64.3 & 61.7 & 64.4 & 64.3 & \textbf{64.7} & 64.3 & \textbf{64.7} \\
    KITTI-Dist       & 45.0 & 84.4 & 83.8 & 83.0 & 84.1 & 83.2 & 82.9 & \textbf{85.9} & 83.4 & 85.1 & 83.6 \\
    dSprites-Loc     & 86.3 & 64.1 & 91.2 & 92.0 & 90.3 & 93.7 & 94.3 & 90.8 & 94.2 & 92.4 & \textbf{95.3} \\
    dSprites-Ori     & 68.1 & 64.5 & 62.3 & 63.8 & \textbf{69.9} & 68.8 & 69.0 & 65.6 & 65.2 & 69.6 & 69.8 \\
    sNORB-Azimuth    & 33.3 & 46.7 & 36.4 & 54.9 & 47.6 & 39.9 & \textbf{55.0} & 45.5 & 52.9 & 45.8 & 52.3 \\
    sNORB-Elevation  & 81.2 & 58.6 & 55.0 & 55.1 & \textbf{91.6} & 90.9 & 89.7 & 59.3 & 57.7 & \textbf{91.6} & 90.8 \\
    \midrule
    \textbf{19-task mean} & 56.9 & 77.2 & 79.8 & 80.3 & 80.4 & 82.5 & 83.0 & 81.2 & 81.6 & 83.2 & \textbf{83.7} \\
    \bottomrule
  \end{tabular*}
\end{table}

\clearpage
\section{Per-Task VPT Results}
\label{app:vpt}

\begin{table}[h!]
  \centering
  \caption{Per-task VTAB-1K test accuracy (\%) in the VPT pipeline (mean $\pm$ SD across five refit seeds), with the selected rates for revised FFT on the right.}
  \label{tab:vpt-per-task}
  \medskip
  \scriptsize
  \setlength{\tabcolsep}{3pt}
  \begin{tabular}{@{}l c cccc c c cc@{}}
    \toprule
    & Original & \multicolumn{4}{c}{Corrected FFT: backbone rates / head rate} & Revised & VPT-Deep & \multicolumn{2}{c}{Selected} \\
    \cmidrule(lr){3-6}\cmidrule(l){9-10}
    Task & FFT & VPT's / tied & ours / tied & VPT's / $10^{-3}$ & ours / $10^{-3}$ & FFT & corrected & LR & Head LR \\
    \midrule
    CIFAR-100 & $50.3_{\pm 0.9}$ & $61.2_{\pm 2.5}$ & $58.8_{\pm 0.7}$ & $71.3_{\pm 0.2}$ & $72.2_{\pm 0.1}$ & $\mathbf{72.2}_{\pm 0.1}$ & $70.7_{\pm 0.7}$ & $3{\times}10^{-5}$ & $10^{-3}$ \\
    Caltech101 & $88.7_{\pm 0.6}$ & $93.5_{\pm 0.3}$ & $93.2_{\pm 0.3}$ & $94.1_{\pm 0.2}$ & $92.0_{\pm 0.6}$ & $92.0_{\pm 0.6}$ & $\mathbf{92.1}_{\pm 0.3}$ & $1{\times}10^{-5}$ & $10^{-3}$ \\
    DTD & $64.4_{\pm 1.1}$ & $67.0_{\pm 0.4}$ & $67.0_{\pm 1.2}$ & $71.6_{\pm 0.5}$ & $71.7_{\pm 0.2}$ & $71.7_{\pm 0.2}$ & $\mathbf{72.6}_{\pm 0.4}$ & $1{\times}10^{-5}$ & $10^{-3}$ \\
    Flowers102 & $97.4_{\pm 0.3}$ & $97.6_{\pm 0.7}$ & $97.3_{\pm 0.3}$ & $99.4_{\pm 0.0}$ & $99.2_{\pm 0.0}$ & $\mathbf{99.2}_{\pm 0.0}$ & $98.9_{\pm 0.1}$ & $1{\times}10^{-5}$ & $10^{-3}$ \\
    Pets & $86.8_{\pm 0.5}$ & $87.4_{\pm 0.7}$ & $86.3_{\pm 0.7}$ & $91.3_{\pm 0.2}$ & $91.2_{\pm 0.2}$ & $\mathbf{91.2}_{\pm 0.2}$ & $90.9_{\pm 0.2}$ & $1{\times}10^{-5}$ & $10^{-3}$ \\
    SVHN & $87.1_{\pm 0.6}$ & $89.6_{\pm 0.4}$ & $87.8_{\pm 0.6}$ & $89.8_{\pm 0.7}$ & $87.6_{\pm 0.4}$ & $\mathbf{89.8}_{\pm 0.7}$ & $78.6_{\pm 3.1}$ & $2.5{\times}10^{-4}$ & $10^{-3}$ \\
    SUN397 & $39.1_{\pm 0.5}$ & $43.4_{\pm 0.4}$ & $39.1_{\pm 0.4}$ & $56.9_{\pm 0.4}$ & $57.7_{\pm 0.2}$ & $\mathbf{57.7}_{\pm 0.2}$ & $56.0_{\pm 1.1}$ & $1{\times}10^{-5}$ & $10^{-3}$ \\
    \addlinespace[3pt]
    Camelyon & $78.9_{\pm 1.2}$ & $86.5_{\pm 0.7}$ & $84.6_{\pm 0.7}$ & $84.5_{\pm 0.9}$ & $84.2_{\pm 0.7}$ & $\mathbf{84.6}_{\pm 0.7}$ & $84.4_{\pm 1.0}$ & $1{\times}10^{-5}$ & tied \\
    EuroSAT & $94.4_{\pm 0.4}$ & $95.1_{\pm 0.5}$ & $95.8_{\pm 0.2}$ & $95.5_{\pm 0.2}$ & $95.2_{\pm 0.3}$ & $\mathbf{95.2}_{\pm 0.3}$ & $94.6_{\pm 1.2}$ & $3{\times}10^{-5}$ & $10^{-3}$ \\
    RESISC45 & $82.7_{\pm 0.8}$ & $85.9_{\pm 0.6}$ & $83.8_{\pm 0.9}$ & $87.4_{\pm 0.2}$ & $84.9_{\pm 0.3}$ & $\mathbf{85.9}_{\pm 0.6}$ & $83.0_{\pm 0.2}$ & $2.5{\times}10^{-4}$ & tied \\
    Retinopathy & $73.2_{\pm 0.2}$ & $74.0_{\pm 1.6}$ & $74.0_{\pm 0.4}$ & $73.4_{\pm 1.6}$ & $72.8_{\pm 1.4}$ & $\mathbf{74.0}_{\pm 0.4}$ & $73.0_{\pm 2.0}$ & $3{\times}10^{-5}$ & tied \\
    \addlinespace[3pt]
    CLEVR-Count & $59.4_{\pm 1.6}$ & $77.1_{\pm 1.2}$ & $75.8_{\pm 1.2}$ & $74.5_{\pm 1.6}$ & $75.0_{\pm 0.9}$ & $\mathbf{77.1}_{\pm 1.2}$ & $74.0_{\pm 3.4}$ & $5{\times}10^{-5}$ & tied \\
    CLEVR-Dist & $59.7_{\pm 2.3}$ & $64.8_{\pm 1.7}$ & $65.7_{\pm 1.8}$ & $57.8_{\pm 1.9}$ & $60.5_{\pm 1.8}$ & $\mathbf{64.8}_{\pm 1.7}$ & $59.2_{\pm 0.9}$ & $5{\times}10^{-5}$ & tied \\
    DMLab & $41.9_{\pm 1.9}$ & $49.0_{\pm 0.7}$ & $50.1_{\pm 0.1}$ & $48.9_{\pm 1.0}$ & $49.8_{\pm 0.5}$ & $\mathbf{50.1}_{\pm 0.1}$ & $47.0_{\pm 0.5}$ & $1{\times}10^{-4}$ & tied \\
    KITTI-Dist & $70.5_{\pm 4.0}$ & $77.8_{\pm 1.6}$ & $80.0_{\pm 0.9}$ & $78.6_{\pm 1.3}$ & $78.7_{\pm 1.1}$ & $\mathbf{77.8}_{\pm 1.6}$ & $75.9_{\pm 3.2}$ & $2.5{\times}10^{-4}$ & tied \\
    dSprites-Loc & $58.8_{\pm 2.9}$ & $82.8_{\pm 1.0}$ & $83.0_{\pm 1.9}$ & $83.0_{\pm 0.7}$ & $82.7_{\pm 1.6}$ & $\mathbf{82.8}_{\pm 1.0}$ & $61.1_{\pm 34.6}$ & $2.5{\times}10^{-4}$ & tied \\
    dSprites-Ori & $47.4_{\pm 0.3}$ & $52.4_{\pm 0.7}$ & $53.8_{\pm 0.6}$ & $52.0_{\pm 0.6}$ & $54.1_{\pm 0.9}$ & $\mathbf{54.1}_{\pm 0.9}$ & $51.2_{\pm 1.1}$ & $3{\times}10^{-5}$ & $10^{-3}$ \\
    sNORB-Azimuth & $28.0_{\pm 0.3}$ & $34.9_{\pm 1.5}$ & $34.3_{\pm 0.7}$ & $33.2_{\pm 1.5}$ & $32.4_{\pm 0.5}$ & $\mathbf{34.9}_{\pm 1.5}$ & $31.0_{\pm 0.7}$ & $2.5{\times}10^{-4}$ & tied \\
    sNORB-Elevation & $22.0_{\pm 1.4}$ & $44.1_{\pm 1.2}$ & $45.4_{\pm 1.3}$ & $38.9_{\pm 0.7}$ & $40.3_{\pm 1.1}$ & $45.4_{\pm 1.3}$ & $\mathbf{45.5}_{\pm 2.2}$ & $3{\times}10^{-5}$ & tied \\
    \midrule
    \textbf{19-task mean} & $64.8_{\pm 0.2}$ & $71.8_{\pm 0.1}$ & $71.4_{\pm 0.3}$ & $72.8_{\pm 0.1}$ & $72.8_{\pm 0.1}$ & $73.7_{\pm 0.1}$ & $70.5_{\pm 1.6}$ & & \\
    \bottomrule
  \end{tabular}
\end{table}

\end{document}